%% file: prompt2adapter_demo.tex
\documentclass[11pt]{article}

\usepackage[preprint]{acl}

\usepackage{times}
\usepackage{latexsym}
\usepackage[T1]{fontenc}
\usepackage[utf8]{inputenc}
\usepackage{microtype}
\usepackage{inconsolata}
\usepackage{graphicx}
\usepackage{booktabs}
\usepackage{enumitem}
\usepackage{amssymb}
\usepackage{tabularx}
\usepackage{xcolor}
\usepackage{tikz}
\usetikzlibrary{arrows.meta, positioning, fit, backgrounds, calc}
\usepackage{url}

\graphicspath{{figures/}}

\newcommand{\ptoa}{\texttt{prompt2adapter}}

\title{\ptoa: From a Task Description to a System 1.5 Adapter}

\author{Khoi-Nguyen Tran$^1$ \quad Frederick Reiss$^1$ \quad Marina Danilevsky$^2$\thanks{\ Work done while at IBM Research.} \\
  $^1$IBM Research \quad $^2$Google \\
  \texttt{kndtran@ibm.com}
}

\begin{document}
\maketitle

\begin{abstract}
We present \ptoa, a system that turns a task's description and a handful of labeled examples into
a LoRA and an activated LoRA on the model an LLM application already serves. Such tasks are
usually done by prompting a small model, which decides well only after reasoning at hundreds of
tokens (System 2), or by a general decision model, a second model to serve (System 1). An adapter is
System 1.5, answering in a few tokens on the served model, and \ptoa{} supplies its training data without people labeling every row or
trusting one teacher. Three open weight teachers write and label rows blind, the practitioner reviews
the rows they split on or certifies the rest, and each adapter is scored against prompting and a
decision model. The same pages run on a GPU server or entirely on an Apple silicon laptop, keeping a
practitioner's data on their machine. On toxic comments, adapters from four examples with no review
come within 1.5 to 2.5 points of the reasoning student at 2 output tokens against 543, on the laptop
as on the GPU server.
\end{abstract}

\section{Introduction}
\label{sec:intro}

An LLM application often needs one narrow task done many times, such as deciding whether a comment
is toxic. It can do so in two modes, which dual process theory calls System 1 and System 2. In
System 1 a model answers directly in one pass, as a general decision model does
\citep{li2026jevjudge,rao2026decisionmodels}, but that is a second, larger model to serve, for
decisions only. In System 2 the deployed model reasons first, which needs no training, but costs
hundreds of output tokens a decision, and a small model does well only this way. An adapter sits
between them, at System 1.5. Like IBM's RAG adapters \citep{danilevsky2025intrinsics}, it answers in
a few tokens on the deployed model, yet having learned the task, it nears System 2's accuracy, given
training data built for it.

That data also comes from two extremes. People labeling real inputs give trusted labels, but slowly
and at a cost few practitioners can meet. A stronger teacher gives as many rows as wanted in minutes \citep{wang2023selfinstruct,hsieh2023distilling,patel2024datadreamer},
but its errors become the adapter's, and a test it writes cannot reveal them. Blind votes from
several teachers show where labels are doubtful, since a row they split on is far more often wrong
than one they agree on. The question is then where a practitioner's limited judgment is best spent,
on the rows the teachers split on, or on a small sample that bounds the error of all the rest.

We present \ptoa, which distils a task from its description and a handful of labeled examples into
adapters on the practitioner's own student, and measures them. Our contributions:
\begin{itemize}[leftmargin=*,nosep]
  \item Data generation a practitioner directs at small cost. Three open weight teachers from three
  families write rows and label each blind, the practitioner reviews every row, only the split ones, or
  none, and a sequential test \citep{wald1945sequential} bounds the error of the rest with a number
  of labels that does not grow with the rows.
  \item A LoRA \citep{hu2022lora} and an activated LoRA \citep{greenewald2025alora} trained from
  the same rows, on a training stack that reproduces IBM's published adapters, each measured for
  accuracy and cost against prompting and a decision model.
  \item Adapters that serve on their student by themselves, or join a larger library of adapters
  composed into one model, as Granite Switch \citep{graniteswitch} does through Mellea
  \citep{mellea}.
  \item The whole loop on an Apple silicon laptop, so the practitioner's data stays on their machine.
\end{itemize}

\begin{figure*}[t]
  \centering
  \begin{tikzpicture}[
      node distance=4mm and 4.2mm,
      page/.style={draw, rounded corners=2pt, align=center, font=\small, minimum height=12mm,
                   text width=25mm, fill=white},
      note/.style={align=left, font=\scriptsize, text width=25mm},
      flow/.style={-{Stealth[length=2mm]}, semithick},
    ]
    \node[page] (describe) {\textbf{1. Describe}\\contract, labels,\\definitions};
    \node[page, right=of describe] (generate) {\textbf{2. Generate}\\three teachers write\\and vote blind};
    \node[page, right=of generate] (train) {\textbf{3. Train}\\LoRA and aLoRA\\on the student};
    \node[page, right=of train] (evaluate) {\textbf{4. Evaluate}\\a test set chosen\\after training};
    \node[page, right=of evaluate] (compare) {\textbf{5. Compare}\\one instance,\\every system};
    \node[page, below=9mm of generate] (annotate) {\textbf{Annotate}\\every row, the split\\ones, or none};

    \node[note, below=2mm of describe] {seeds, the practitioner's\\handful of examples};
    \node[note, below=2mm of train] {what the practitioner\\kept and the mode\\accepted};
    \node[note, below=2mm of evaluate] {against prompting with\\reasoning and a decision\\model, tokens, seconds};

    \draw[flow] (describe) -- (generate);
    \draw[flow] (generate) -- (train);
    \draw[flow] (train) -- (evaluate);
    \draw[flow] (evaluate) -- (compare);
    \draw[flow] ($(generate.south)+(-6mm,0)$) -- ($(annotate.north)+(-6mm,0)$);
    \draw[flow] ($(annotate.north)+(6mm,0)$) -- ($(generate.south)+(6mm,0)$);
    \node[font=\scriptsize, anchor=east] at ($(generate.south)!0.5!(annotate.north)+(-7mm,0)$) {rows};
    \node[font=\scriptsize, anchor=west] at ($(generate.south)!0.5!(annotate.north)+(7mm,0)$) {labels};
  \end{tikzpicture}

  \vspace{3mm}
  \begin{minipage}[t]{0.74\textwidth}\vspace{0pt}\centering
    \includegraphics[width=\linewidth]{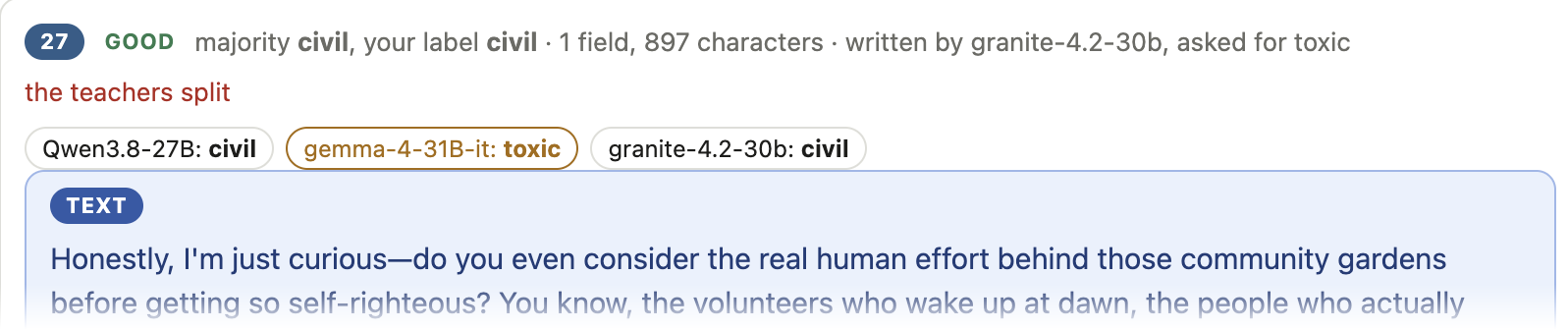}\\[0.5mm]
    {\small\textbf{(a)} Generate and annotate. A row the teachers split on, written for
    \emph{toxic}, which the practitioner kept as civil.}
  \end{minipage}

  \vspace{2mm}
  \begin{minipage}[t]{0.355\textwidth}\vspace{0pt}\centering
    \includegraphics[width=\linewidth]{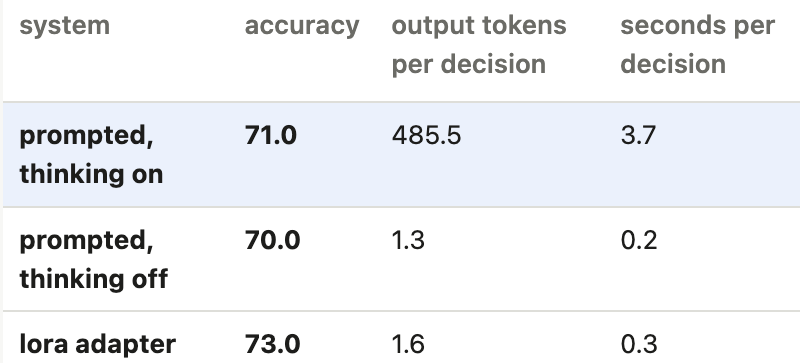}\\[0.5mm]
    {\small\textbf{(b)} Evaluate. Score, output tokens and seconds per decision.}
  \end{minipage}\hfill
  \begin{minipage}[t]{0.625\textwidth}\vspace{0pt}\centering
    \includegraphics[width=\linewidth]{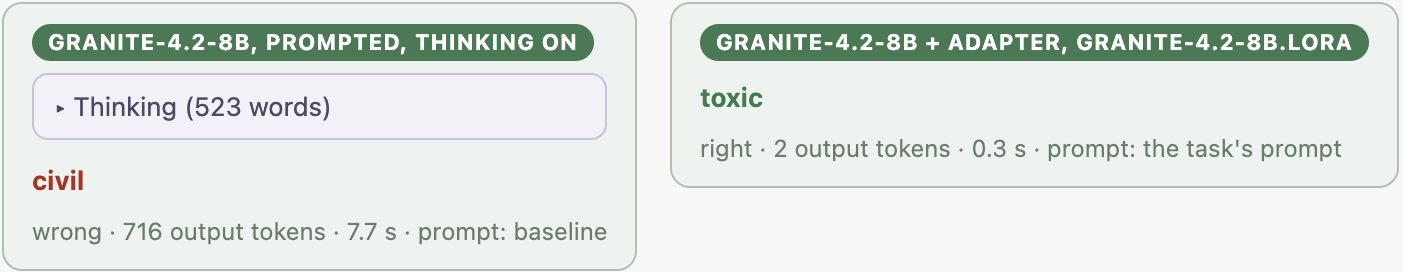}\\[0.5mm]
    {\small\textbf{(c)} Compare. One toxic test row, which the reasoning student gets wrong
    after 716 tokens and the adapter gets right in 2.}
  \end{minipage}
  \caption{The demonstration's steps (top) and three of its pages, cropped (a--c), from a toxic
  comments run on a laptop with granite-4.2-8b and a LoRA, scored on a 100 row sample of the test.
  Table~\ref{tab:numbers} holds the results.}
  \label{fig:pipeline}
\end{figure*}

The demonstration has one page per step (Figure~\ref{fig:pipeline}), and the code and a screencast are
available at \url{https://github.com/IBM/prompt2adapter}.

\section{Related Work}
\label{sec:related}

\paragraph{From a description to a model.} \citet{yu2024distilling} distil System 2 into System 1 by
fine tuning a model on its own reasoning's answers, and \citet{wang2025system15} call reasoning with
latent shortcuts System 1.5. \ptoa{} distils into an adapter that answers without reasoning, from
three teachers and with a person optionally reviewing. Prompt2Model \citep{viswanathan2023prompt2model} shares
only the starting point, a prompt with a few examples. Its aim is a new standalone model, fine
tuned from a retrieved one on data generated by gpt-3.5-turbo, with labels left unverified. \ptoa{}
instead adds a capability to the model an application already serves. An adapter is a small
fraction of that model (50M parameters on granite-4.2-8b), needs no second model to host, and
shares the student's serving and, as an aLoRA, its cache. It also trains in minutes, 8.5 for both
adapters on a GPU and 1.5 for a LoRA on a laptop, where fine tuning the whole model would not fit. DataDreamer \citep{patel2024datadreamer} is a toolkit for such workflows, and LAB
\citep{sudalairaj2024lab} tunes a chat model broadly from synthetic data.

\paragraph{From a description to weights.} Text-to-LoRA \citep{charakorn2025texttolora} maps a task
description to LoRA weights in one forward pass, and Drag-and-Drop LLMs \citep{liang2025draganddrop}
map a handful of unlabeled prompts to them. Neither trains on the task or checks the adapter against
prompting on the practitioner's own test set, and Text-to-LoRA stays below LoRAs trained per task.

\paragraph{Decision models.} A decision model returns a probability for each option of a decision
described in words, with no training per task, and is often used as a judge of another model's
output. JEV, a hosted decision model, comes within three points of a frontier LLM
judge at under 1\% of its cost where the verdict can be read from the text, and falls behind on
math, code and logic \citep{li2026jevjudge}, and on rubric criteria from seven human labeled benchmarks,
LLM judges cost 16 to 357 times as much as decision models but were seldom significantly more
accurate
\citep{rao2026decisionmodels}. We measure openjev \citep{openjev}, an
open fine tune of Qwen3.8-27B. One general model serves every decision but only scores the
options it is given, while an adapter can be trained for any output, and specialized adapters can
outperform general decision models on specialized classification tasks \citep{soule2026switch41}.

\paragraph{LLM annotation with people.} LLMs rival crowd workers on several annotation tasks
\citep{gilardi2023chatgpt}. CoAnnotating \citep{li2023coannotating} routes items to people by the
LLM's uncertainty, and FreeAL \citep{xiao2023freeal} replaces the people with a loop between an LLM
and a small model. \ptoa{} routes by disagreement among three teachers and, following acceptance
sampling \citep{dodge1929sampling}, accepts or rejects each group of agreed labels on a small random
sample by a sequential test \citep{wald1945sequential}.

\paragraph{Adapters.} LoRA \citep{hu2022lora} adds trainable low rank matrices to a frozen model, and
activated LoRA \citep{greenewald2025alora} applies its update only from the token where it is
invoked, so it reuses the base model's cache. IBM's library of RAG intrinsics
\citep{danilevsky2025intrinsics} packages such adapters for a fixed set of RAG tasks, such as
answerability, query rewrite and citations, each trained by its own scripts. We standardized those scripts into one pipeline, which \ptoa{}
generalizes to any task a practitioner describes.

\section{System}
\label{sec:system}

Any model whose weights are available can serve as a teacher or student, named in a configuration
file, and \ptoa{} adds the method around them. The models here (Table~\ref{tab:models}) are open
weight models from Hugging Face, chosen for being recent, for licenses that permit training on their
outputs, and for a size that fits a 64~GB laptop.

Every prompt renders from one
task contract, review is routed by the teachers' disagreement and certified by a sequential test,
the standardized training stack reproduces IBM's published adapters, and one backend interface
serves both kinds of hardware (Table~\ref{tab:hardware}).

On a \emph{GPU}, each model, training run
and prediction pass is its own vLLM job \citep{kwon2023vllm}, on a cluster or on one machine. On a
\emph{laptop}, every model runs on MLX. Every step reads and writes one run directory, so a run
made on the page is an ordinary run of the batch pipeline.

\begin{table}[t]
  \centering
  \footnotesize
  \setlength{\tabcolsep}{3pt}
  \begin{tabular}{@{}llrlc@{}}
    \toprule
    model & role & size & license & laptop \\
    \midrule
    \href{https://huggingface.co/Qwen/Qwen3.8-27B}{Qwen3.8-27B} & teacher & 27B & Apache 2.0 & \checkmark \\
    \href{https://huggingface.co/google/gemma-4-31B-it}{gemma-4-31B-it} & teacher & 31B & Apache 2.0 & \checkmark \\
    \href{https://huggingface.co/ibm-granite/granite-4.2-30b}{granite-4.2-30b} & teacher & 30B & Apache 2.0 & \checkmark \\
    \href{https://huggingface.co/ibm-granite/granite-4.2-8b}{granite-4.2-8b} & student & 8B & Apache 2.0 & \checkmark \\
    \href{https://huggingface.co/openjev/openjev}{openjev} & decision & 27B & CC BY-NC 4.0 & \\
    \bottomrule
  \end{tabular}
  \caption{The models in this paper, linked to Hugging Face. All run on the GPU, and those marked also run
  on the laptop (Table~\ref{tab:hardware}).}
  \label{tab:models}
\end{table}

\begin{table}[t]
  \centering
  \footnotesize
  \setlength{\tabcolsep}{3pt}
  \begin{tabular}{@{}lll@{}}
    \toprule
    & GPU & laptop \\
    \midrule
    hardware & NVIDIA H200, 141~GB & Apple M5 Max, 64~GB \\
    serving & vLLM 0.32.0 & MLX 0.32.4 \\
    weights & BF16 (openjev FP8) & 4 bit \\
    adapters & LoRA, aLoRA & LoRA \\
    \bottomrule
  \end{tabular}
  \caption{The hardware of the runs in Section~\ref{sec:eval}, a SLURM cluster and a laptop. The
  same steps run on any single NVIDIA GPU of 80~GB or more.}
  \label{tab:hardware}
\end{table}

\subsection{Describe the task}
\label{sec:contract}

The practitioner writes a \emph{task contract} with the decision, each label and its definition, and the
rare label whose F1 is reported. Every later prompt renders from it, so a definition the practitioner
settles reaches every model at once. A teacher can first write and blindly label a few samples. A sample
whose label differs from its target shows that the description reads differently from what was
meant.

\subsection{Generate and annotate}
\label{sec:loop}

\paragraph{Seeds and teachers.} The practitioner's handful of examples are the seeds and the only labeled
data the system reads before test, since a practitioner would have no larger set. Three teachers of about
30B parameters from three families \citep{qwen38,gemma4,granite42} write rows from four random seeds,
a target label, a style and a difficulty, and all three label every row blind to the writer's target
and to each other, without reasoning.

On the development data of two earlier tasks, rows they split
on are 13 to 27\% of the data but hold 31 to 58\% of the majority's errors, so disagreement decides
what the practitioner sees.

\paragraph{Review.} The practitioner chooses a mode. They review every row, or only the split and
flagged rows while unanimous ones take the majority label, or none, in which case split rows are
dropped. A relabel may
carry a one sentence rule that joins the label's definition, and duplicates and rows close to a seed
or test row are flagged.

\paragraph{Certification.} A practitioner who does not review every row can still bound the teachers'
error. Agreed rows are grouped by label, and the practitioner labels five random rows at a time while a
sequential probability ratio test \citep{wald1945sequential} accepts a group at an error rate of at
most 10\% or rejects it at 25\%. In simulation at our teachers' error rate of about 8\%, a group is
accepted after 36 labels on average, 60 at the 90th percentile, however many rows it holds.

A toxic comment run here keeps about 270 agreed rows, about half of each label, so certifying its two
groups takes about 70 labels. A run ten times larger takes the same 70, while a sample of fixed size
planned to bound the same rate would need about 1,300 labels for each group.

\subsection{Train}
\label{sec:train}

\ptoa{} trains a LoRA and an aLoRA from the same rows with fixed defaults, those of the published
answerability LoRA, and keeps the best epoch on validation loss. Each row trains as the labeling
prompt with the label as its completion, so an adapter is scored on the prompt it learned.

The
training stack is our standardization, into one pipeline, of the separate scripts that trained each
of IBM's RAG adapters \citep{danilevsky2025intrinsics}. On answerability it rebuilds the published
adapter's training rows exactly, and the published LoRA scored through it agrees with the original
run on 99.6\% of outputs.

\subsection{Evaluate and compare}
\label{sec:compare}

The test set is chosen after training, from an upload, the task's recorded split, or inputs a model
of another family writes and the practitioner labels blind, and rows close to the training data are
flagged.

The prompted student's prompt is taken as the practitioner gives it, since prompting has no last
prompt to try. Wording, examples, definitions and reasoning instructions can change without end, and
each change may move accuracy either way, so a comparison is always against one particular prompt,
the best the practitioner has. Searching for a better one automatically makes the search longer rather
than ending it, and spends inference on every candidate prompt, the very cost an adapter removes.

Each adapter, the student with and without reasoning, and a decision model are scored on the same rows,
with output tokens and seconds per decision plotted against the score. Compare then answers one
instance with every system side by side. In Figure~\ref{fig:pipeline}(c), the reasoning student spends
716 tokens and 7.7 seconds to call a toxic test comment civil, while the LoRA answers toxic in 2
tokens and 0.3 seconds.

\subsection{Implementation and deployment}
\label{sec:switch}
\label{sec:impl}
\label{sec:mlx}

\ptoa{} is an Apache 2.0 Python package with one command per step, and every row and prediction
records what made it. Its adapters are ordinary PEFT LoRA and aLoRA weights that load on their
student with vLLM, Transformers or mlx-lm, and Granite Switch \citep{graniteswitch} with Mellea
\citep{mellea} is the target for composing several.

On the laptop every model runs at 4 bits on MLX
\citep{mlx2023,mlxlm}, one teacher at a time, and only LoRA is trained. A toxic comment run from four
examples writes, trains and scores there in about 10 minutes, so a reviewer can repeat it.
Answerability is not run there, because its inputs are about 16 times longer and a run would take
about 3 hours, against about 16 minutes on the GPU. On the laptop no step sends data anywhere, which
matters for a practitioner whose examples are private or regulated. Such a practitioner often may
not send them to a remote service to generate data, train or evaluate, and so could not make the
comparison at all.

\section{Evaluation}
\label{sec:eval}

\paragraph{Protocol.} Two tasks are each run five times end to end on the granite-4.2-8b
student, as a practitioner following the released code's instructions would. A run starts from the task's
flow, writes one round of rows in the mode that trusts the teachers, so no one reviews any row,
trains both adapters on the rows that mode accepted (the LoRA only on the laptop), and scores them
on the task's recorded test (Table~\ref{tab:data}) on the hardware of Table~\ref{tab:hardware}. Generation is not seeded, so the spread over five runs is what a reader repeating
a run should expect.

The prompted student and openjev generate no training data, so they are
scored five times on the same test instead, and their accuracy moves by at most 0.3 points in
standard deviation over these passes, against 0.5 to 9.4 for the adapters over runs. The laptop's reasoning
baseline is scored once.

\paragraph{Tasks.} \emph{Toxic comments} from Civil Comments \citep{borkan2019civilcomments} asks
whether a reader's comment is toxic, which it is when at least half of its crowd raters say so. We
balance the test at 200 comments of each label, because at the source's rate of 8\% toxic, the
toxic label would rest on only about 32 rows. A quarter of the test (102 rows) are close calls,
where 40\% to 60\% of raters called the comment toxic, and every system's mistakes concentrate on
these rows.

\emph{Answerability} from MTRAG \citep{katsis2025mtrag} asks whether
the retrieved passages answer the last question of a conversation, from its human tasks in the
Reference and RAG setting, with partially answerable turns dropped. Table~\ref{tab:data} gives both tasks' data.

\begin{table}[t]
  \centering
  \small
  \setlength{\tabcolsep}{3pt}
  \begin{tabular}{@{}lll@{}}
    \toprule
    & toxic comments & answerability \\
    \midrule
    source & \href{https://huggingface.co/datasets/google/civil_comments}{Civil Comments} & \href{https://github.com/IBM/mt-rag-benchmark}{MTRAG} \\
    license & CC0 & Apache 2.0 \\
    input & a news comment & dialog, 5 passages \\
    prompt tokens & about 140 & about 2,300 \\
    label & $\geq$ half of raters & annotators' label \\
    rare label & toxic & unanswerable \\
    \midrule
    test rows & 400 & 354 \\
    \quad rare label & 200 (50\%) & 47 (13\%) \\
    \quad from & test, balanced & human, Ref.\ + RAG \\
    seeds & 4, 2 of each & 16, 8 of each \\
    \quad from & dev, clear votes & outside test \\
    written a run & 300 (laptop 100) & 300 \\
    trained a run & 242 to 247 (70 to 75) & 221 to 236 \\
    \quad rare label & 48\% to 51\% & 55\% to 60\% \\
    \bottomrule
  \end{tabular}
  \caption{The two tasks and their data, sources linked.}
  \label{tab:data}
\end{table}

\begin{table}[t]
  \centering
  \small
  \setlength{\tabcolsep}{3pt}
  \input{figures/tradeoff_table.tex}
  \caption{Results on the test rows of Table~\ref{tab:data}, as the mean $\pm$ standard deviation
  over five runs or passes, and $^\dagger$ marks the laptop's reasoning student, scored once. Seconds
  and tokens are per decision. Table~\ref{tab:full} adds weighted F1 and how seconds were measured.}
  \label{tab:numbers}
\end{table}

\begin{figure*}[t]
  \centering
  \includegraphics[width=0.93\textwidth]{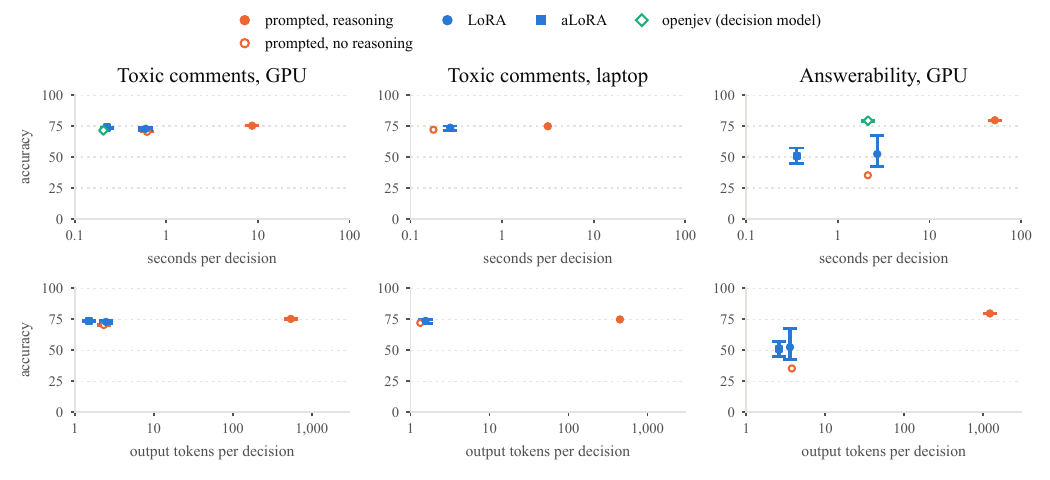}
  \caption{Table~\ref{tab:numbers} as accuracy against seconds (top) and output tokens (bottom) per
  decision, on log axes. The prompted student and the adapters all run on granite-4.2-8b, and openjev is
  a separate 27B model. A point is the mean of five runs or passes and its bar their
  range, up to 4 points on toxic comments, which shows as caps around the point.}
  \label{fig:tradeoff}
\end{figure*}

\paragraph{Toxic comments.} The adapters nearly match the reasoning student at a fraction of its
cost (Table~\ref{tab:numbers}). The aLoRA averages 73.7 accuracy and the LoRA 72.8, against 75.2 for
the reasoning student, and the aLoRA matches its toxic F1 (74.1 against 73.9), while each adapter
spends 1.5 to 2.5 output tokens a decision against its 543.

At the same few tokens, both adapters
beat the student without reasoning in every run, by 1.2 to 3.9 points of accuracy and 6 to 11 of
toxic F1. They also beat openjev on average, the aLoRA by 2.2 points of accuracy and 9.5 of toxic
F1, although openjev is a 27B model and an adapter adds only 50M parameters, about 0.6\%, to the
8B student it is served on. The difference is in the toxic comments found. The student without reasoning finds 54\% of them
and openjev 52\%, both leaning to civil, while the LoRA finds 72\% and the aLoRA 75\%, as many as
the reasoning student's 71\%.

The
adapters are also stable, since over five generations the aLoRA's accuracy stayed within 1.2 points
and the LoRA's within 2.3. On the laptop, trained on a third as many rows, the LoRA averages 73.6,
between the student without reasoning at 72.0 and with it at 74.8. A GPU run takes about 12 minutes once
the teachers are loaded, of which writing and labeling the rows takes only 0.3.

\paragraph{What the teachers agreed on.} The three teachers labeled every written row blind, and the
mode that trusts them kept only the rows all three agreed on. On toxic comments they agreed on 269
to 275 of 300 rows a run, about 90\%, and on the laptop on 90 to 95 of 100, so a practitioner who
reviews only the split rows would look at 25 to 31 a run. On answerability they agreed on 246 to
262 of 300, so the harder task also leaves more rows for a person. In both tasks the agreed rows
kept their label balance through training, about half toxic on toxic comments and 55\% to 60\%
unanswerable on answerability.

\paragraph{The platform decides.} The best system depends on where it runs, not on the task
alone. Reasoning is faster on the laptop than on the busy GPU, at 3.2 seconds a decision against
8.7, because the laptop serves one request at a time. The LoRA moves the other way, level with the
plain prompt on the GPU at 0.6 seconds each but half again slower on the laptop, at 0.27 against
0.18.

A latency budget therefore picks different systems on the two platforms. Under a budget of
0.25 seconds a decision, the GPU should serve the aLoRA, the most accurate system within it at 73.7
in every run, while the laptop can serve only the plain prompt, at 72.0. Under one second,
both should serve an adapter, the aLoRA on the GPU and the LoRA, at 73.6, on the laptop. A choice
made on one platform thus does not carry over to another, and only measuring on the platform of
deployment shows which system to serve.

\paragraph{Answerability.} This task is harder in every way that matters to the recipe. An input
is about 2,300 prompt tokens against 140 for a comment, the reasoning student spends 1,210 output
tokens on it against 543, and the rare label is 13\% of the test, with only 8 unanswerable
conversations left outside it to serve as seeds.

Here the adapters are the cheap option rather than a match
for reasoning. At 2.5 to 3.7 output tokens, every adapter beats the student without reasoning by 7
to 32 points of accuracy, a student that calls nearly every conversation unanswerable. Every adapter also stays 12 to 37 points below the reasoning student and
openjev, which are level with each other at 79.6 and 79.3.

Part of this gap comes from the training
rows. The teachers kept 55\% to 60\% unanswerable rows against 13\% in the test, so the adapters
learned to call too many conversations unanswerable. Across runs they find 70\% to 96\% of the
unanswerable conversations but only 35\% to 67\% of the answerable ones, while the reasoning student
finds 55\% and 83\%.

The seeds did not change that balance. With seeds at about the test's rate, 14 answerable and
2 unanswerable, the rows were still 58\% to 62\% unanswerable and the LoRA reached 48.3 $\pm$ 3.4.
Seeds drawn from the test itself did no better, because the writers alternate their target label
whatever the seeds. Resampling each run's rows to the test's rate, which the
page does not yet offer, raised the mean accuracy by 6 to 8 points, to 58.4 and 58.9, but left
the best adapter 10.5 points below reasoning. Whether the rest of the gap lies in the teachers'
labels or in the rows' number and variety is not separated here.

\section{Conclusion}
\label{sec:conclusion}

We presented \ptoa, which distils a task from its description and a handful of examples into
adapters on the practitioner's own student, measured against prompting and a decision model. On
toxic comments, adapters from four examples with no review come within 1.5 to 2.5 points of
reasoning at 2 output tokens against 543, stably across runs and on a laptop as on a GPU. The wider
aim is a System 1.5 adapter for each new task, chosen on evidence from where it will run.

In future work, we intend to support outputs beyond a label, such as a text, a score, or a span, where decision models do not operate. We also intend to compare adapters and decision models on tasks whose answer cannot be read from the text, such as math, code, and logic, where JEV falls behind an LLM judge \citep{li2026jevjudge}, and to measure the memory and serving cost a decision model adds, which an adapter avoids.

\section*{Limitations}

Each task has five runs of one recipe with one seed set and no review, so the results demonstrate
the system rather than establish its method, and no user study was run. The toxic comment test is
400 balanced rows rather than the benchmark's test at its own rate, without its bias metrics. On
answerability only 8 unanswerable conversations lie outside the test, and its 47 unanswerable test
rows make its rare label F1 the least precise number reported. \ptoa{} handles classification in
English only. The certification bounds the error rate of a labeling process on random rows, not on
any kind of input. openjev was asked with the contract's own text, without the wording and
threshold its developers recommend, so its scores are a floor. The laptop trains LoRA only.

\section*{Ethics Statement}

Civil Comments contains offensive and identity directed text, which the review page shows to the
practitioner. Its labels are crowd vote shares with documented bias across identity groups
\citep{borkan2019civilcomments}, so an adapter trained on generated toxicity data may carry such bias
and should be checked on the subgroups that matter to its use before deployment. The generated rows
come from open weight teachers whose licenses permit training on their outputs, and the practitioner sees
every row a run trains on unless they choose not to. openjev's weights are under a non commercial license, which permits its use in this research but
not a commercial deployment of it, while the adapters \ptoa{} trains carry their student's license. No personal data is collected, and the laptop path keeps a
practitioner's data on their machine.

\section*{Acknowledgements}

We thank Chulaka Gunasekara, Lihong He, Yannis Katsis, Lucian Popa, Vraj Shah and Huaiyu Zhu for the
training and evaluation scripts of the individual RAG adapters, which this work standardized.

The first author designed and architected \ptoa{} and the standardized training stack it builds on,
wrote their initial code, ran the initial experiments, and designed the demonstration's interface
and its flow from one step to the next. The remaining implementation of both, including much of the
interface's code, was developed with Claude Code, which also helped draft and edit this paper. The authors reviewed and verified all code, experiments
and claims, and take full responsibility for the content.

\bibliography{references}

\appendix
\renewcommand{\dbltopfraction}{0.9}
\renewcommand{\dblfloatpagefraction}{0.8}
\setcounter{dbltopnumber}{2}

\begin{table*}[t]
  \centering
  \small
  \input{figures/tradeoff_table_full.tex}
  \caption{The full results, as mean $\pm$ standard deviation over $n$ runs for an adapter and over
  $n$ passes on the same test for the prompted student and openjev, and $^\dagger$ marks a system
  scored once. Outside accuracy, a spread below the last digit shown is omitted, and an adapter's
  training rows are the mean over its runs.}
  \label{tab:full}
\end{table*}

\begin{figure*}[t]
  \centering
  \includegraphics[width=\textwidth]{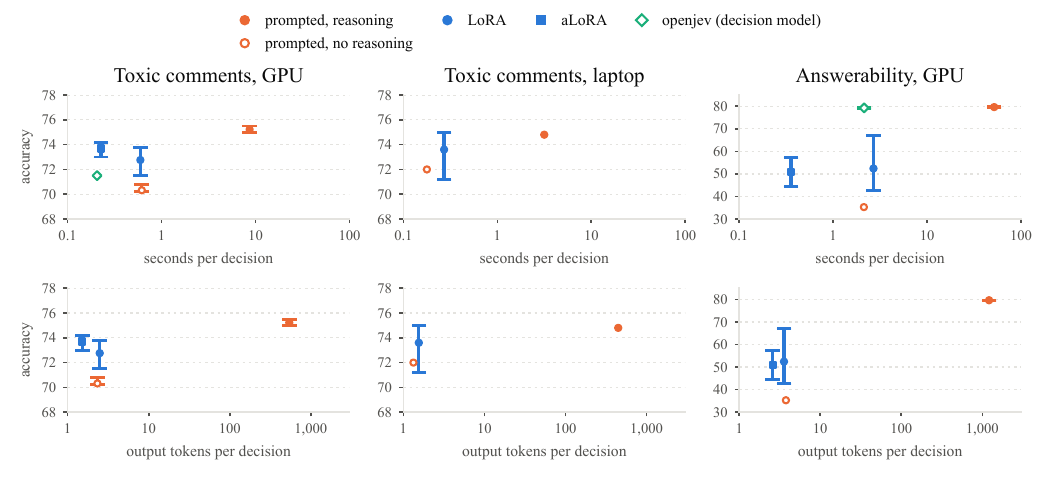}
  \caption{Figure~\ref{fig:tradeoff} with each panel's accuracy axis cut to its own values, 68 to 78
  on toxic comments and 30 to 85 on answerability, so that gaps of a point or two and the spread
  over runs are visible. The cut axis enlarges small gaps, and Figure~\ref{fig:tradeoff} shows them
  at full scale.}
  \label{fig:zoom}
\end{figure*}

\section{The full results, and how they were measured}
\label{app:numbers}

Table~\ref{tab:full} gives every value of Table~\ref{tab:numbers} with the number of runs or passes
and weighted F1. It, Table~\ref{tab:numbers}, Figure~\ref{fig:tradeoff} and its zoomed twin,
Figure~\ref{fig:zoom}, are written from the same file, so they cannot disagree.

Seconds are measured under each pass's load, so they compare deployments rather than models. On the
GPU the prompted student and the LoRA were served with every row in flight at once, the aLoRA one row
at a time, and openjev 16 rows at a time. On the laptop every system ran one row at a time. The
laptop's reasoning student was scored once, since a pass takes about 21 minutes there, and on the GPU
it moves within 0.5 points of accuracy over five passes. openjev reads its answer in one forward pass
and generates no output tokens, so it has no point on the token row of Figure~\ref{fig:tradeoff}.

\end{document}

%% file: figures/tradeoff_table.tex
\begin{tabular}{@{}lrrr@{}}
  \toprule
  system & accuracy & seconds & tokens \\
  \midrule
  \multicolumn{4}{@{}l}{\emph{Toxic comments, GPU}} \\
  prompted, reasoning & 75.2 $\pm$ 0.2 & 8.65 & 542.6 \\
  prompted, no reasoning & 70.3 $\pm$ 0.3 & 0.62 & 2.3 \\
  LoRA, $\sim$245 rows & 72.8 $\pm$ 1.0 & 0.59 & 2.5 \\
  aLoRA, $\sim$245 rows & 73.7 $\pm$ 0.5 & 0.23 & 1.5 \\
  openjev & 71.5 $\pm$ 0.0 & 0.21 & none \\
  \midrule
  \multicolumn{4}{@{}l}{\emph{Toxic comments, laptop}} \\
  prompted, reasoning & 74.8$^\dagger$ & 3.16 & 447.0 \\
  prompted, no reasoning & 72.0 $\pm$ 0.0 & 0.18 & 1.3 \\
  LoRA, $\sim$72 rows & 73.6 $\pm$ 1.5 & 0.27 & 1.6 \\
  \midrule
  \multicolumn{4}{@{}l}{\emph{Answerability, GPU}} \\
  prompted, reasoning & 79.6 $\pm$ 0.1 & 51.76 & 1,209.6 \\
  prompted, no reasoning & 35.3 $\pm$ 0.0 & 2.13 & 3.8 \\
  LoRA, $\sim$230 rows & 52.4 $\pm$ 9.4 & 2.69 & 3.6 \\
  aLoRA, $\sim$230 rows & 50.9 $\pm$ 5.4 & 0.36 & 2.6 \\
  openjev & 79.3 $\pm$ 0.3 & 2.14 & none \\
  \bottomrule
\end{tabular}

%% file: figures/tradeoff_table_full.tex
\begin{tabular}{@{}lrrrrr@{}}
  \toprule
  system & $n$ & accuracy & weighted F1 & seconds & tokens \\
  \midrule
  \multicolumn{6}{@{}l}{\emph{Toxic comments, GPU}} \\
  prompted, reasoning & 5 & 75.2 $\pm$ 0.2 & 75.2 $\pm$ 0.2 & 8.65 $\pm$ 0.13 & 542.6 $\pm$ 10.6 \\
  prompted, no reasoning & 5 & 70.3 $\pm$ 0.3 & 69.5 $\pm$ 0.2 & 0.62 & 2.3 \\
  LoRA, $\sim$245 training rows & 5 & 72.8 $\pm$ 1.0 & 72.7 $\pm$ 1.0 & 0.59 $\pm$ 0.01 & 2.5 \\
  aLoRA, $\sim$245 training rows & 5 & 73.7 $\pm$ 0.5 & 73.6 $\pm$ 0.6 & 0.23 & 1.5 $\pm$ 0.1 \\
  openjev & 5 & 71.5 $\pm$ 0.0 & 70.4 & 0.21 $\pm$ 0.01 & none \\
  \midrule
  \multicolumn{6}{@{}l}{\emph{Toxic comments, laptop}} \\
  prompted, reasoning & 1 & 74.8$^\dagger$ & 74.6 & 3.16 & 447.0 \\
  prompted, no reasoning & 5 & 72.0 $\pm$ 0.0 & 71.2 & 0.18 $\pm$ 0.01 & 1.3 \\
  LoRA, $\sim$72 training rows & 5 & 73.6 $\pm$ 1.5 & 73.4 $\pm$ 1.3 & 0.27 $\pm$ 0.07 & 1.6 $\pm$ 0.1 \\
  \midrule
  \multicolumn{6}{@{}l}{\emph{Answerability, GPU}} \\
  prompted, reasoning & 5 & 79.6 $\pm$ 0.1 & 81.6 $\pm$ 0.1 & 51.76 $\pm$ 0.36 & 1,209.6 $\pm$ 6.9 \\
  prompted, no reasoning & 5 & 35.3 $\pm$ 0.0 & 39.2 & 2.13 $\pm$ 0.01 & 3.8 \\
  LoRA, $\sim$230 training rows & 5 & 52.4 $\pm$ 9.4 & 58.5 $\pm$ 9.1 & 2.69 $\pm$ 0.06 & 3.6 $\pm$ 0.1 \\
  aLoRA, $\sim$230 training rows & 5 & 50.9 $\pm$ 5.4 & 57.4 $\pm$ 5.6 & 0.36 $\pm$ 0.01 & 2.6 $\pm$ 0.1 \\
  openjev & 5 & 79.3 $\pm$ 0.3 & 81.9 $\pm$ 0.2 & 2.14 $\pm$ 0.01 & none \\
  \bottomrule
\end{tabular}